\documentclass[letterpaper, 10 pt, conference]{ieeeconf}  

\IEEEoverridecommandlockouts                              
\usepackage{cite}
\usepackage{amsmath,amssymb,amsfonts}
\usepackage{algorithmic}
\usepackage{graphicx}
\usepackage{textcomp}
\usepackage{xcolor}
\usepackage{booktabs}
\usepackage{pifont}
\newcommand{\cmark}{\ding{51}}
\newcommand{\xmark}{\ding{55}}
\usepackage{multirow}
\usepackage{tikz}
\usetikzlibrary{arrows.meta,calc,positioning,shapes.geometric}
\usepackage{subfig}

\title{\LARGE \bf REPEAT: A \textbf{R}eal-World \textbf{E}valuation \textbf{P}latform for \textbf{E}xtensive \textbf{A}utonomous \textbf{T}rials 
}

\author{Johannes Hechtl$^{1,2}$, William Hebberd$^{3}$, Cesar Maximiliano Colmonero Martinez$^{1}$, \\ Momen Khalil$^{1}$, Philine Meister$^{1}$, Philipp Schmitt$^{1}$, Ioannis Havoutis$^{3}$, Wolfram Burgard$^{2}$
\thanks{$^{1}$Siemens Research and Predevelopment}%
\thanks{$^{2}$Department of Computer Science and Artificial Intelligence, University
of Technology Nuremberg, Germany}%
\thanks{$^{3}$Oxford Robotics Institute, University of Oxford}}

\begin{document}
\bstctlcite{IEEEexample:BSTcontrol}

\maketitle
\thispagestyle{empty}
\pagestyle{empty}

\begin{abstract}
Evaluating robot policies at the reliability levels required for industrial deployment demands thousands of consecutive real-world episodes, a scale made impractical by the human labor of manual environment resets.
We present REPEAT, a Real-World Evaluation Platform for Extensive Autonomous Trials, built around a suite of self-resetting manipulation tasks that eliminate per-episode human intervention on successful rollouts.
REPEAT comprises five tasks spanning contact-rich insertion (Cube in Hole, USB Plugging), deformable object manipulation (Cloth Flattening, Rubber Band Routing), and sequential pick-and-place (Cube Stacking), each with programmatic success detection that ensures objective, operator-independent success measurement, and a fully automated reset mechanism that triggers on success.
By fixing the initial-state distribution through the reset mechanism rather than the operator, REPEAT also guarantees identical scene conditions across demonstrations and policy rollouts, removing a key source of evaluation variance.
We benchmark $\pi_{0.5}$ in two inference modes across all tasks, and additionally demonstrate that REPEAT's high-throughput infrastructure enables practical real-world reinforcement learning: we collect 700 autonomous rollouts for online RL fine-tuning of $\pi_{0.5}$ on the Cube in Hole task with minimal human involvement.
All task designs, 3D-printable hardware files, and evaluation code will be released publicly to enable reproducible benchmarking in any lab.
\end{abstract}

\section{INTRODUCTION}
Robot policies---ranging from Behavior Cloning (BC) methods to Vision-Language-Action (VLA) models---have demonstrated remarkable capabilities in handling diverse objects across unstructured environments.
However, real-world deployment of these policies remains largely restricted to controlled research environments and trial deployments accompanied by engineers.
Current evaluation benchmarks do not adequately prepare these policies for industrial deployment. While simulated benchmarks such as CALVIN~\cite{mees2022calvin}, VLABench~\cite{zhang2024vlabench}, 
and LIBERO~\cite{liu2023libero} have become standard evaluation environments due to their scalability, they struggle to capture the full complexity of real-world manipulation. 
Contact-rich tasks, which are central to industrial assembly and precise object placement, are particularly difficult to simulate faithfully due to the sim-to-real gap in contact dynamics,
varying friction coefficients, and deformable object behavior~\cite{hoefer2021sim2real}.

Real-world evaluation is therefore essential, although it is expensive.
Each episode requires a human operator to reset the environment, and the number of episodes needed grows quickly: policies must be tested at a scale that exposes rare failure modes and, for industrial deployment, certified to success rates upwards of $99\%$.
This requirement arises because reported success rates typically apply to single, atomic work steps. 
The compound success rate $P_{task}$ is governed by the probability of independent step successes, $P_{task} = p^k$, where $k$ is the number of sequential work steps.
For a workpiece requiring $k = 20$ steps, even a high atomic success rate of $p = 0.99$ drops to $P_{task} = 0.99^{20} \approx 0.817$, resulting in an $18\%$ error rate.
If the policy operates at a $90\%$ success rate, the compound success rate plummets to $0.90^{20}$ which approximately is 0.121.

Improving from $90\%$ to a near $100\%$ success rate is fundamentally difficult, as it requires the robust handling of edge cases, sensor noise, and unusual physical situations. 
Furthermore, accurately distinguishing between two high-performing policies requires a large number of rollouts.
Applying a two-proportion Z-test, the required sample size per policy is
$$n = \frac{(z_{\alpha/2} + z_{\beta})^2 \cdot [p_1(1-p_1) + p_2(1-p_2)]}{(p_1 - p_2)^2},$$
where $z_{\alpha/2} = 1.96$ and $z_{\beta} = 0.842$ are the standard normal critical values for a significance level of $\alpha = 0.05$ and a power of $1 - \beta = 80\%$, respectively.
For statistical significance between even a $90\%$ and a $95\%$ success rate, this yields $n \approx 432$ episodes per policy, or $864$ rollouts in total.
Collecting this many physical rollouts is currently infeasible for most research labs: human operators must reset the environment after every episode, making large-scale evaluation a bottleneck in its own right.

Getting towards a $100\%$ success rate therefore necessitates a new methodology for evaluating robot policies over hundreds of episodes with minimal human intervention. 
To address this, we present REPEAT: A \textbf{R}eal-World \textbf{E}valuation \textbf{P}latform for \textbf{E}xtensive \textbf{A}utonomous \textbf{T}rials. 

We make the following contributions:
\begin{itemize}
    \item \textbf{Five self-resetting real-world manipulation tasks} spanning contact-rich insertion, deformable object manipulation, and sequential pick-and-place, each with programmatic success detection that ensures objective, operator-independent success measurement, and a fully automated reset mechanism that triggers on success, reducing necessary human intervention for high-performing policies.
    \item \textbf{A reproducible evaluation protocol} that fixes the initial-state distribution through the reset mechanism rather than the operator, removing a key source of evaluation variance.
    \item \textbf{Baseline results} for $\pi_{0.5}$ (Sync and RTC inference modes) across all five tasks, establishing reference performance numbers for the community.
    \item \textbf{A real-world RL demonstration} showing that REPEAT's high-throughput infrastructure enables practical online RL: we collect 700 autonomous rollouts for ARLI fine-tuning of $\pi_{0.5}$ on the Cube in Hole task with minimal human involvement.
    \item \textbf{Open-source artifacts:} all task designs, 3D-printable hardware files, and evaluation code will be released to enable reproducible benchmarking in any lab.
\end{itemize}

\section{RELATED WORK}
The pursuit of reproducible evaluation in robotic manipulation has yielded diverse benchmarking frameworks, spanning simulated environments, standardized hardware, and autonomous evaluation architectures. Below we survey the work most relevant to REPEAT, organized by theme.

\subsection{Vision-Language-Action Models and Behavior Cloning Policies}
REPEAT is designed to evaluate the class of policies that has emerged from large-scale imitation learning and VLA pre-training.
Behaviour Cloning methods such as ACT~\cite{zhao2023act} and Diffusion Policy~\cite{chi2023diffusionpolicy} demonstrated strong manipulation performance with modest compute; VLA models including RT-2~\cite{brohanRT2VisionLanguageActionModels2023}, \(\pi_0\)~\cite{black2025pi0}, and \(\pi_{0.5}\)~\cite{black2025pi05} extended this to broad cross-task generalization.
As these models grow more capable, distinguishing them requires evaluation at a scale that manual resets make impractical.

\subsection{Simulated Benchmarks and Digital Twins}
Simulated benchmarks provide scalable evaluation across procedurally varied
lighting conditions, object positions, and language instructions.
MetaWorld~\cite{yu2020metaworld} and RLBench~\cite{james2020rlbench} initiated
large-scale multi-task benchmarking; subsequent frameworks such as
Behavior-1K~\cite{li2023behavior}, Habitat~\cite{szot2021habitat}, and
ManiSkill~\cite{gu2023maniskill} broadened the task distribution.
Robosuite~\cite{zhu2020robosuite} provided a modular simulation framework
focused on manipulation primitives and reproducible baselines.
ManiSkill2~\cite{gu2023maniskill2} and ManiSkill3~\cite{tao2024maniskill3}
accelerated evaluation throughput with GPU-parallelized rendering.
For language-conditioned long-horizon tasks, CALVIN~\cite{mees2022calvin}
chains sub-tasks under natural language commands, while
LIBERO~\cite{liu2023libero} isolates generalization axes such as object
identity, spatial layout, and scene context.
VLABench~\cite{zhang2024vlabench} adds long-horizon reasoning challenges.

Despite their scalability, simulations suffer from a significant sim-to-real gap, particularly for contact-rich tasks~\cite{hoefer2021sim2real}. Techniques such as domain randomization~\cite{tobin2017domainrandomization,peng2018simtoreal}
can narrow this gap, but surveys~\cite{hoefer2021sim2real,zhao2020sim2realsurvey} show that meaningful discrepancies persist, especially for tasks involving contact dynamics and deformable objects. Real-to-sim pipelines such as SimplerEnv~\cite{simplerenv2024} and PolaRiS~\cite{polaris2024}
offer high-fidelity digital twins for checkpoint selection, but cannot replace physical evaluation for assessing true policy reliability.

\subsection{Real-World Manipulation Benchmarks}
Foundational efforts to standardize physical evaluation include the
ROBEL~\cite{ahn2020robel} platform, which introduced low-cost hardware for
real-world reinforcement learning benchmarks, and
RB2~\cite{dasari2021rb2},
which provided reproducible setups for fundamental
manipulation behaviors.
To test out-of-distribution generalization, The
Colosseum~\cite{colosseum2024} applies 14 systematic environmental
perturbations, while RoboCAS~\cite{robocas2024} and
SceneReplica~\cite{scenereplica2024} target spatial reasoning in dense
clutter and precise 6D pose estimation, respectively.

For evaluating VLAs on physical hardware, VLA-REPLICA~\cite{vlareplica2024}
provides a low-cost, standardized setup to test visual semantics and out-of-distribution
capabilities.
ManipulationNet~\cite{manipulationnet2024} utilizes decentralized auditing to
evaluate complex physical skills, and RoboArena~\cite{roboarena2024}
aggregates pairwise A/B policy evaluations across distributed institutions,
gaining evaluation diversity at the cost of large per-rollout effort.
For industrial contact-rich tasks, the NIST Assembly Task Boards~\cite{nist2024}
and the multi-modal REASSEMBLE dataset~\cite{reassemble2024} quantify
capabilities in high-precision tasks such as peg insertions and gear meshing.
FurnitureBench~\cite{heo2023furniturebench} extends this to long-horizon
assembly sequences requiring multi-stage contact planning.

As summarized in Table~\ref{tab:benchmark_comparison}, existing benchmarks lack one or more of the features that rigorous real-world evaluation demands: programmatic success detection, automated resets, and a controlled initial-state distribution. REPEAT is designed to address all of these gaps simultaneously.

\begin{table}[h]
\centering
\caption{Comparison of real-world manipulation benchmarks.\\  \cmark~= yes, \xmark~= no, $\sim$~= partial.}
\label{tab:benchmark_comparison}
\renewcommand{\arraystretch}{1.2}
\resizebox{\columnwidth}{!}{%
\begin{tabular}{l ccccc}
\toprule
\textbf{Benchmark} & \textbf{\shortstack{Automated\\Reset}} & \textbf{\shortstack{Success\\Detection}} & \textbf{\shortstack{Contact-\\Rich}} & \textbf{\shortstack{Open\\Hardware}} & \textbf{\shortstack{Reproducible\\Initial Distribution}} \\
\midrule
RB2~\cite{dasari2021rb2}                   & \xmark & \xmark & \cmark & $\sim$ & \xmark \\
ManipulationNet~\cite{manipulationnet2024} & \xmark & \cmark & \cmark & $\sim$ & $\sim$ \\
FurnitureBench~\cite{heo2023furniturebench} & \xmark & \cmark & \cmark & \cmark & \cmark \\
VLA-REPLICA~\cite{vlareplica2024}          & \xmark & \xmark & \xmark & \cmark & \xmark \\
NIST Task Boards~\cite{nist2024}           & \xmark & \xmark & \cmark & $\sim$ & \xmark \\
AutoEval~\cite{autoeval2024}               & $\sim$ & \cmark & \xmark & $\sim$ & \xmark \\
\midrule
\textbf{REPEAT (ours)}                     & \cmark & \cmark & \cmark & \cmark & \cmark \\
\bottomrule
\end{tabular}%
}
\end{table}

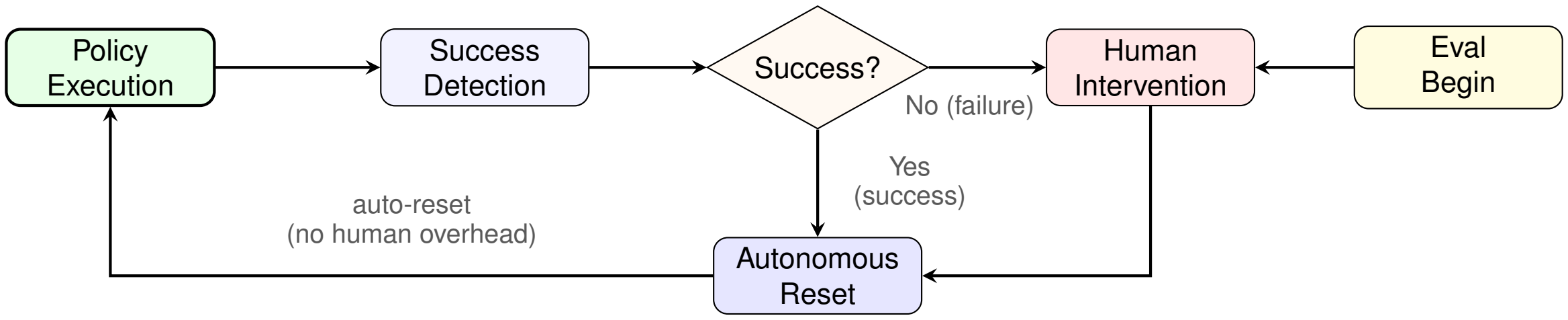
\begin{figure*}[t]
    \centering
    \begin{tikzpicture}[scale=0.82, every node/.style={transform shape},
        box/.style={draw, rounded corners, minimum width=2.5cm, minimum height=0.9cm,
                    align=center, font=\sffamily\normalsize, fill=blue!5},
        dec/.style={diamond, draw, aspect=1.8, minimum width=1.4cm,
                    align=center, font=\sffamily\normalsize, fill=orange!5},
        arr/.style={-stealth, thick},
        lbl/.style={font=\sffamily\small, color=black!65}
    ]

    \node[box, fill=green!10, thick]  (policy) at (0.0,  0) {Policy\\Execution};
    \node[box]                         (detect) at (4.5,  0) {Success\\Detection};
    \node[dec]                         (check)  at (8.5,  0) {Success?};
    \node[box, fill=red!10]            (human)  at (12.5, 0) {Human\\Intervention};
    \node[box, fill=blue!10]           (reset)  at (8.5, -2.5) {Autonomous\\Reset};
    \node[box, fill=yellow!15]         (begin)  at (16.2, 0) {Eval\\Begin};

    \draw[arr] (policy) -- (detect);
    \draw[arr] (detect) -- (check);
    \draw[arr] (check)  -- node[below=2mm, lbl, pos=0.35] {No (failure)} (human);

    \draw[arr] (check.south) -- node[right=3mm, align=center, lbl] {Yes\\(success)} (reset.north);

    \draw[arr] (human.south) -- (human.south |- reset.east)
               -- (reset.east);

    \draw[arr] (reset.west) -- node[above=2mm, align=center, lbl] {auto-reset\\(no human overhead)} (policy.south |- reset.west)
               -- (policy.south);

    \draw[arr] (begin.west) -- (human.east);

    \end{tikzpicture}
    \caption{\textbf{The REPEAT Evaluation Loop.} Unlike traditional benchmarks requiring manual resets, REPEAT utilizes programmatic success detection and self-resetting physical mechanisms. This enables continuous policy execution over hundreds of episodes ($N>100$) to statistically verify industrial-grade reliability (\emph{e.g.}, $99\%$ success rates) with minimal human intervention.}
    \label{fig:loop}
\end{figure*}

\subsection{Reset-Free and Autonomous Evaluation}
The need for automated environment resets has long been recognized in
reinforcement learning. As the field moves toward long-horizon tasks such as FurnitureBench~\cite{heo2023furniturebench}, the human labor required for environment resetting has become a critical bottleneck.
Eysenbach \emph{et al.}~\cite{eysenbach2018leavetrace} introduced the principle of \emph{leave-no-trace}: training a dedicated reset policy alongside the task policy to return the environment to a safe initial state, enabling autonomous data collection without human intervention.
Gupta \emph{et al.}~\cite{gupta2021resetfree} extended this to multi-task dexterous manipulation, learning reset behaviors jointly with task behaviors through shared representations. Sharma \emph{et al.}~\cite{sharma2023selfimproving} demonstrated end-to-end
autonomous visuomotor RL that cycles between task and reset behaviors
continuously.

SERL~\cite{serl2024} integrates automated resets natively into a
sample-efficient real-robot RL pipeline via forward-backward co-training, achieving high performance on manipulation tasks in hours rather than days. AutoEval~\cite{autoeval2024} takes a benchmark-oriented perspective, using localized reset policies and visual success classifiers to enable 24/7 autonomous evaluation of generalist robot policies, eliminating the vast majority of human supervision time.

REPEAT complements these algorithmic advances by providing a \emph{standardized hardware and software platform}, in which reset behavior is built into the physical task design itself—requiring no learned reset policy and thus applying equally to any policy being evaluated. SERL is the closest work in spirit to REPEAT, but is an RL training framework rather than a benchmark: it provides concepts and a software pipeline, not standardized task hardware or evaluation protocols. Where SERL's resets are learned behaviors---requiring a trained reset policy whose reliability depends on the quality of its training data---REPEAT encodes reset logic directly into the physical task design. This makes REPEAT's resets a deterministic, hardware-level procedure that does not require training and is unaffected by the policy under evaluation, enabling it to serve as a neutral benchmarking platform for any policy.

\section{BENCHMARK DESIGN}

The REPEAT evaluation loop is illustrated in Fig.~\ref{fig:loop}. REPEAT is built around four design goals that together enable rigorous, reproducible real-world benchmarking.

\subsection{Programmatic Success Detection}
\label{sec:success_detection}
Without an objective success criterion, the human operator becomes part of the measurement process.
This introduces systematic bias: different operators may disagree on borderline cases (\emph{e.g.}\ whether a plug is \emph{fully} or only \emph{mostly} inserted), and the same operator may be inconsistent across a long session.
REPEAT eliminates this by requiring that every task has a fully programmatic success criterion without any human judgement involved.

\subsection{Automated Reset on Success}
\label{sec:resettable_design}
A second design goal is that every task can be reset automatically---without a human operator---after a successful episode.
This requires deliberate task design: the successful end state must be one from which a passive mechanical mechanism can reliably return the scene to a valid initial state.
Not every manipulation task satisfies this; REPEAT's tasks are specifically designed so that success leaves objects in a known, recoverable configuration.
Programmatic success detection (Section~\ref{sec:success_detection}) is a prerequisite: the system must know that success occurred in order to trigger the reset.

This enables high-throughput unattended evaluation and online reinforcement learning---the setup can run for hundreds of episodes overnight without any human present.

Automated resetting is only possible after a \emph{successful} episode, because only then is the scene in a known, controlled state.
Failed episodes leave the scene in an unpredictable configuration---the space of possible failures is effectively infinite---and always require a human operator to restore the successful end state before the automated reset can proceed.
This is an unavoidable consequence of physical entropy.
The key benefit of self-resetting is therefore not the elimination of all human intervention, but the elimination of intervention on every \emph{successful} episode, which constitutes the vast majority of episodes for any competent policy.

\subsection{Controlled Initial-State Distribution}
A fundamental requirement for fair policy comparison is that every episode begins from the same distribution of initial states---independently of who runs the experiment.
In benchmarks that rely on a human operator to place objects before each episode, the initial-state distribution is implicitly defined by that operator's habits and varies across labs, shifts, and individuals.
This means a policy's measured performance is partly a function of who reset the environment, not just what the policy does.

The automated reset mechanism directly solves this: because the reset mechanism---not the operator---always establishes the scene, the initial-state distribution is fully determined by the hardware.
This guarantees that the training distribution (from demonstration collection) and the evaluation distribution are identical, and that results are directly comparable across runs on the same setup.
The initial state must be \emph{randomized} rather than fixed: a fixed starting position would allow a policy to succeed by memorizing a single trajectory rather than genuinely understanding the task.

\subsection{Global Sourcing and Comparability}
\label{sec:sourcing}
A benchmark is only useful if it can be replicated. REPEAT is designed so that any robotics lab worldwide can build and run it. All custom structural components are 3D-printable from our custom STL files, which will be made publicly available.
Where off-the-shelf parts are required, we specify a \emph{category} rather than a specific product (\emph{e.g.}\ ``a USB-A cable'' rather than a particular model), so that locally available items can be substituted.

This sourcing approach comes with an inherent comparability trade-off.
Task objects such as cables or cloth will differ slightly between labs in stiffness, texture, and geometry, introducing between-lab variance that cannot be eliminated.
REPEAT's primary comparability guarantee is therefore \emph{within} a single setup: because the reset mechanism---not the operator---always establishes the scene, the initial-state distribution is fully controlled, and results collected on the same hardware are directly comparable.
Results across different setups are approximately comparable, with residual variance attributable to robot kinematics, gripper compliance, camera placement, and object-level variation.

\section{TASKS}
\label{sec:tasks}

\begin{figure*}[t]
    \centering
    \includegraphics[width=\textwidth]{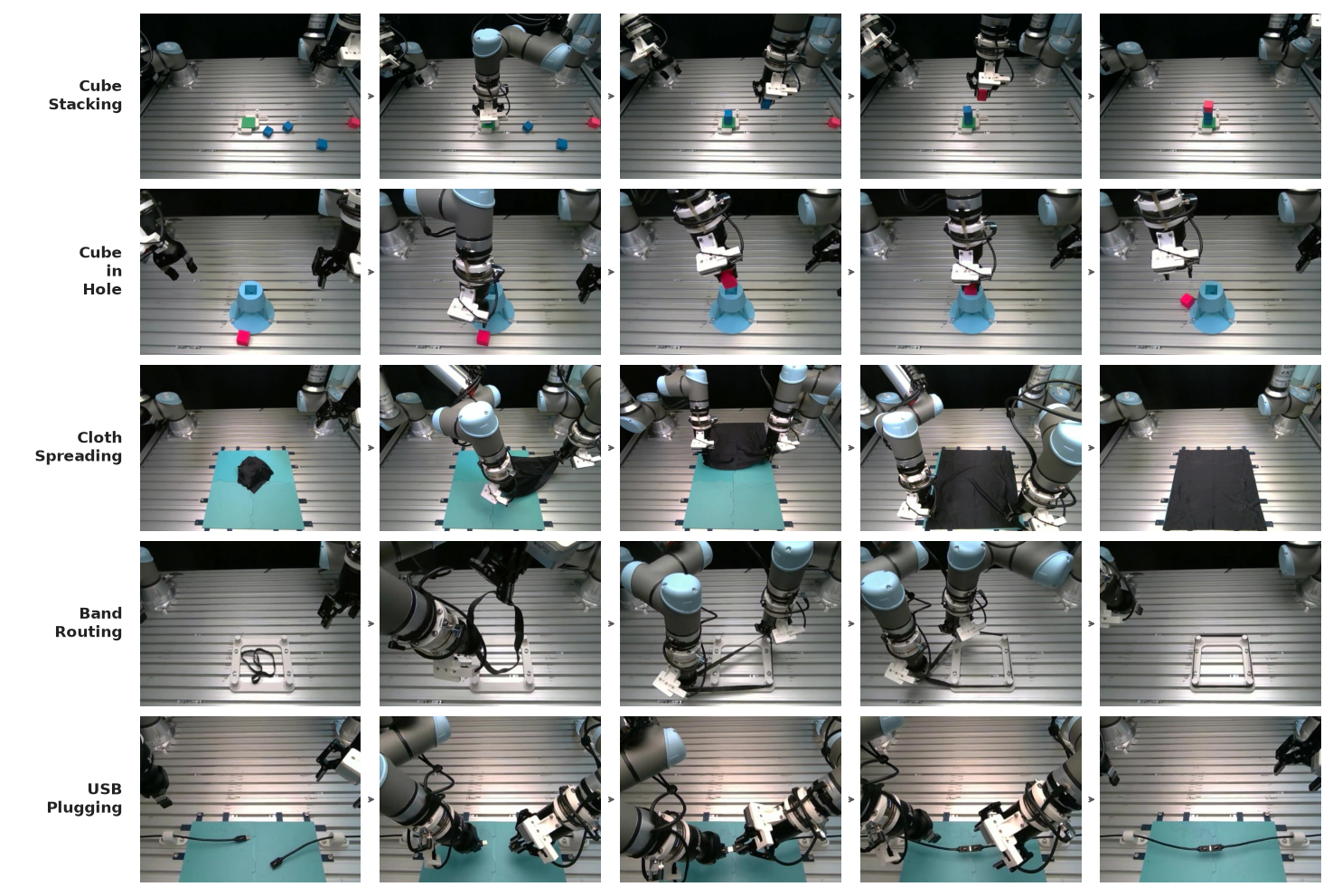}
    \caption{Keyframe sequences for all five REPEAT tasks. Each row shows five representative frames from a single episode, illustrating the progression from initial state to task completion. From top to bottom: Cube Stacking, Cube in Hole, Cloth Flattening, Rubber Band Routing, and USB Plugging.}
    \label{fig:task_overview}
\end{figure*}

REPEAT comprises five manipulation tasks shown in Fig.~\ref{fig:task_overview}, each with programmatic success detection and an automated reset mechanism built into the physical task design.

\subsection{Cube in Hole}
\label{sec:task_cube_in_hole}
The Cube in Hole task is a contact-rich insertion challenge analogous to peg-in-hole assembly.
The robot must locate a cube lying on the work surface, grasp it, and insert it vertically into a tight-fitting hole at the top of a 3D-printed structure.
The hole is dimensioned with only a 0.5\,mm clearance on each side, leaving minimal tolerance for lateral misalignment and requiring a compliant robot or controller to succeed reliably through contact without jamming.

\textbf{Success detection.}
A Time-of-Flight (ToF) sensor is mounted inside the structure directly below the hole.
When the cube passes through the opening, it occludes the sensor, registering a distance reading below a calibrated threshold; the episode is logged as successful immediately.
If no success is registered within 30\,s, the episode is logged as a failure.

\textbf{Reset mechanism.}
After a successful insertion, the cube falls onto an internal cone, which deflects it outward to a randomized position around the base of the structure. This passive reset requires no actuators and returns the scene to a varied initial state without human intervention.

\textbf{Hardware.}
The assembly uses two 3D-printed parts, an Arduino Nano, and a ToF sensor; STL files and firmware will be released.

\subsection{Cloth Flattening}
\label{sec:task_cloth_flattening}
The Cloth Flattening task requires the robot to take a crumpled cloth and spread it flat over a color-contrasting base plate until at least 97.5\% of the base surface is covered, targeting deformable-object manipulation that is notoriously difficult to simulate faithfully.
We use a 35\,cm $\times$ 35\,cm black microfiber cloth; any color that is visually distinguishable from the base is valid.
A parametric script generates a 3D-printable base for any rectangular cloth size.

\textbf{Success detection.}
An overhead RGB camera captures the scene after the robot returns to its home position; a color segmentation mask measures coverage of the base plate, and the episode is marked successful if coverage exceeds 97.5\%.
The episode time limit is 120\,s.

\textbf{Reset mechanism.}
The robot grasps the flattened cloth at a point midway between its center and one corner, lifts it clear of the base, and releases it.
The single off-center grasp produces a varied, unpredictable crumple each time, yielding a diverse initial-state distribution without any additional mechanism.

\subsection{Cube Stacking}
\label{sec:task_cube_stacking}
The Cube Stacking task requires the robot to build a stable tower from four cubes on a fixed base, with a distinctively colored (pink) cube placed on top.
After each reset the cubes are scattered in randomized positions within a bumpered task area.
This evaluates semantic color discrimination, sequential manipulation under self-occlusion, and stable placement without tight mechanical tolerances.

\begin{figure}[h]
    \centering
    \subfloat[Zoomed color filtered image.]{
  \includegraphics[width=0.25\paperwidth,angle=90]{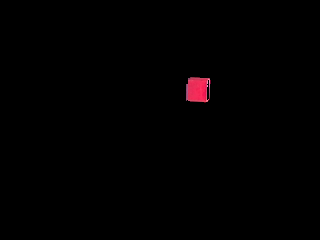}
  \label{fig:stack_color_filter}
}
\subfloat[Contour, center and target box.]{
  \includegraphics[width=0.25\paperwidth,angle=90]{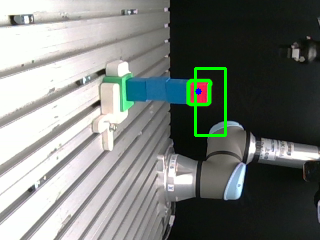}
  \label{fig:stack_contour}
}
    \caption{Success detection method for the cube stacking task.}
    \label{fig:stack_success_detection}
    
\end{figure}

\textbf{Success detection.}
A side-view camera image is captured after the robot returns to its home position.
A color filter isolates the pink cube (Fig.~\ref{fig:stack_color_filter}); the episode is marked successful if its centroid lies within a target bounding box (Fig.~\ref{fig:stack_contour}) and its pixel area confirms it is atop the tower rather than placed behind it.
The episode time limit is 60\,s, with early stopping once success is detected.

\textbf{Reset mechanism.}
A robot arm sweeps the tower off the base; bumpers around the perimeter keep cubes within the workspace, leaving them in randomized positions for the next episode.

\textbf{Hardware.}
The same cube geometry as Section~\ref{sec:task_cube_in_hole} is reused, with one cube printed in pink. Task difficulty scales with the number of cubes.

\subsection{Rubber Band Routing}
\label{sec:task_rubber_band}
Inspired by cable routing, this task requires the robot to stretch a rubber band around four posts, testing manipulation of a flexible, elastic object.

\begin{figure}[t]
    \centering
    \subfloat[Zoomed in input image.]{
  \includegraphics[width=0.25\paperwidth,angle=90]{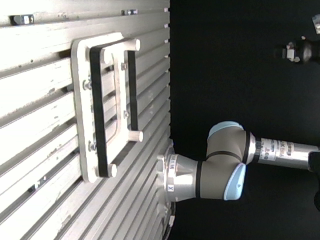}
}
\subfloat[Overlay of filter and masks.]{
  \includegraphics[width=0.25\paperwidth,angle=90]{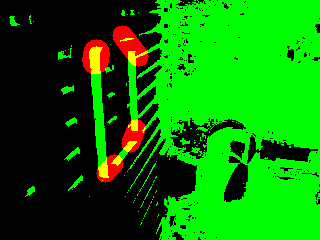}
}
    \caption{Success detection mechanism for the elastic band routing task. Green pixels show color filter output. Red pixels show position masks. Yellow pixels pass color and position filters and are counted to determine success.}
    \label{fig:band_success_detection}
\end{figure}

\textbf{Success detection.}
After the robot backs off, colored pixels in the four corners of an overhead image are counted (Fig.~\ref{fig:band_success_detection}); the episode is successful if all four corners are covered. The time limit is 90\,s, with early stopping on success.

\textbf{Reset mechanism.} The task is reset by a teached robot motion, grasping the band near one of the pegs and pulling it upward before dropping it back onto the task area.

\textbf{Hardware.}
STL files for the frame will be released. The elastic band is 15\,mm wide, 2\,mm thick, with an unstretched diameter of $\approx$640\,mm.

\subsection{USB Plugging}
\label{sec:task_usb_plugging}
The USB Plugging task requires the robot to connect two USB cable ends---one male, one female.
The connector must be aligned both laterally and rotationally before insertion, making this the highest-precision task in the benchmark.
We were unable to train a policy to a meaningful success rate; the task is included as a challenge target for future work.

\textbf{Success detection.}
One cable is plugged into the host computer, and a USB flash drive is plugged into the other cable. Successful connection is detected when the drive is mounted. The time limit is 60\,s.

\textbf{Reset mechanism.}
The arms move to the outside of the cable holders grasp the cable near the holder where the position is known, and pull outward, disconnecting the cable. The holders allow the cable to move through but not the plugs.

\textbf{Hardware.}
Two 3D-printed holders fix each cable in two directions while allowing it to slide through; STL files will be released. Two USB-A extension cables ($\approx$0.9\,m) are required.

\section{EXPERIMENTS}
\label{sec:experiments}

To demonstrate the utility of REPEAT as a benchmarking platform, we evaluate $\pi_{0.5}$~\cite{black2025pi05}, a flow-matching VLA pre-trained on diverse robot data and fine-tuned on our task demonstrations, in two inference modes:
\begin{itemize}
    \item \textbf{$\pi_{0.5}$ Sync}: synchronous inference, where the policy waits for each action chunk to complete before predicting the next.
    \item \textbf{$\pi_{0.5}$ RTC}: Real-Time Chunking~\cite{black2025rtc}, an inference scheme that overlaps action execution with the next chunk prediction, enabling lower-latency and more reactive control.
\end{itemize}
We evaluate $\pi_{0.5}$ as it represents the current state of the art in general-purpose manipulation policies and provides the high baseline performance that makes large-$N$ evaluation and RL fine-tuning most informative.
In addition, we demonstrate that REPEAT's high-throughput infrastructure makes online RL fine-tuning practical in a real-world setting.
We apply \textbf{ARLI}~\cite{zhu2026arli}---a recent RL fine-tuning method for VLAs---to further improve the $\pi_{0.5}$ policy on the Cube in Hole task.

\subsection{Experimental Setup}

\textbf{Hardware platform.}
REPEAT is robot- and software-agnostic: any manipulator cell with a robot arm, a gripper, and one or more RGB cameras can host the benchmark, and the task hardware is expected to work with most manipulators used in RL and BC research.
Our reference implementation uses two UR5e 6-DoF robot arms in a bimanual configuration, one equipped with a Robotiq 2F-85 parallel gripper and one with a Robotiq Hand-E gripper.
A bimanual setup is not strictly required: Cube in Hole, Cube Stacking, and potentially Cloth Flattening and Rubber Band Routing can be performed with a single arm.
Visual observations are captured at 640$\times$480 pixels using Intel RealSense cameras: a wrist-mounted camera for close-up manipulation views and a static overhead camera for full-scene observation.
All results reported in this paper use this setup.

For each task, we collect 200 demonstrations via kinesthetic teaching on this platform.
All policies receive the same observation stack: wrist RGB, overhead RGB, and the robot's proprioceptive state.
Each policy--task combination is evaluated over the number of consecutive autonomous episodes stated in Table~\ref{tab:results} using REPEAT's self-resetting infrastructure; a human operator intervenes only in the event of an unrecoverable failure (\emph{e.g.}, hardware collision).
We report \emph{success rate} (binary, \%) with 95\% Wilson score confidence intervals.

\subsection{Results}

\begin{table*}[t]
\centering
\caption{Policy evaluation results using $\pi_{0.5}$~\cite{black2025pi05} across all five REPEAT tasks, trained on 200 demonstrations each. SR = success rate (\%) with 95\% Wilson score confidence intervals. Results with under 10\% success rate are omitted.}
\label{tab:results}
\renewcommand{\arraystretch}{1.15}
\begin{tabular}{l ccccc}
\toprule
 & \textbf{Cube in Hole} & \textbf{Cloth Flattening} & \textbf{Cube Stacking} & \textbf{Rubber Band Routing} & \textbf{USB Plugging} \\
\midrule
 $\pi_{0.5}$ RTC SR  & 80.42\% $\pm$ 5.42\% & 23.04\% $\pm$ 8.04\% & 82.75\% $\pm$ 3.29\% & 24.96\% $\pm$ 8.27\% & -- \\
$\pi_{0.5}$ Sync SR  & 65.21\% $\pm$ 6.53\% & -- & 83.35\% $\pm$ 3.25\% & -- & -- \\
Rollouts  & 200 & 100 (RTC Only) & 500 & 100 (RTC Only) & -- \\
\bottomrule
\end{tabular}
\end{table*}

Table~\ref{tab:results} summarizes the evaluation results. The cube-based tests show the highest success rates using RTC as well as synchronous. Cube Stacking shows little difference between the two methods, while the success rate of Cube in Hole is reduced significantly. This is likely due to the smoother motions produced by RTC having an easier time getting the cube into the hole.

The flexible tasks, Cloth Flattening and Rubber Band Routing, had much lower success rates using RTC and failed to show significant success when operating synchronously during initial testing, and so were not tested extensively. The model struggled with the chaotic ways in which these tests behaved as well as the manipulation of flexible materials.

USB Plugging took 28 attempts to get a single success using RTC and so was not attempted synchronously or for extensive rollouts. The robot struggled to pick up the connectors correctly and align them for insertion.

Despite the low success rates of some of our experiments, the whole process was greatly simplified as reset and evaluation were both automatic, with manual intervention only required after failed runs. During the Cube rollouts, the robot was able to run for several successive rollouts without any intervention, allowing a thousand rollouts to be conducted in less than 20 hours of running the robot. 

\subsection{Online RL Fine-Tuning}
\label{sec:rl_finetuning}

Beyond benchmarking BC policies, REPEAT's automated reset infrastructure enables a qualitatively different use case: online reinforcement learning directly in the real world.
Each successful episode triggers an immediate autonomous reset, so the RL agent can collect experience continuously without human intervention between rollouts---a prerequisite for any practical real-world RL loop.

To demonstrate this, we fine-tune our $\pi_{0.5}$ baseline on the Cube in Hole task using ARLI~\cite{zhu2026arli}, a recent RL fine-tuning algorithm for VLAs based on DSRL~\cite{wagenmaker2025dsrl}.
We run a total of 700 autonomous rollouts, with the REPEAT platform handling all resets on successful episodes and flagging the rare failure episodes for human intervention.

Over the 700-rollout training run, 648 episodes succeeded and triggered an automatic reset, requiring human intervention in only 52 cases---a \textbf{92.6\% reduction} in resets compared to fully manual operation.
Evaluated on the final 100 rollouts, $\pi_{0.5}$+ARLI achieves a success rate of 94.00\% $\pm$ 4.85\% on Cube in Hole, compared to the $\pi_{0.5}$ RTC baseline of 80.42\% $\pm$ 5.42\%.

The key takeaway is not the magnitude of improvement, but what it demonstrates about the platform: 700 real-world RL rollouts were collected with minimal human involvement, a scale that is impractical without automated resetting.
This positions REPEAT as infrastructure not only for evaluating policies but for training large-scale real-world RL experiments that have so far been confined to simulation.

\section{CONCLUSIONS}
We contribute: (i) five self-resetting real-world manipulation tasks covering contact-rich insertion, deformable object manipulation, and sequential pick-and-place; (ii) a reproducible evaluation protocol with programmatic success detection that fixes the initial-state distribution independently of the operator; (iii) baseline results for $\pi_{0.5}$ (Sync and RTC) across four of the tasks; and (iv) a demonstration that the same infrastructure supports large-scale real-world RL, collecting 700 autonomous rollouts for ARLI fine-tuning with minimal human involvement.

A recurring observation in robot learning is that algorithmic progress outpaces our ability to evaluate it rigorously in the real world.
Manual resets impose a hard ceiling on evaluation throughput, which means that the difference between a $95\%$ and a $99\%$ success rate---the gap that matters most for deployment---is rarely measured at all.
REPEAT is a step toward removing that ceiling: by making the environment itself responsible for resetting, evaluation throughput scales with robot speed rather than human availability.

The platform's central limitation is the converse of this strength: automated resets only trigger on success, so the human labor saved is proportional to how well the tested policy already performs.
For low-success-rate policies, the benefit is modest; the platform becomes most powerful precisely when policies are approaching deployment-grade reliability and large-$N$ evaluation is most needed.
Future work should focus on failure-recovery mechanisms that extend autonomous operation deeper into the low-success regime, as well as long-horizon tasks that chain multiple REPEAT primitives to stress-test compound reliability.





\bstctlcite{IEEEexample:BSTcontrol}
\bibliographystyle{IEEEtran}
\bibliography{IEEEabrv,literature}

\end{document}